\documentclass{article}
\PassOptionsToPackage{numbers,sort&compress}{natbib}
\usepackage[preprint]{neurips_2026}
\usepackage[utf8]{inputenc}
\usepackage[T1]{fontenc}
\usepackage{amsmath,amssymb}
\usepackage{graphicx,booktabs}
\usepackage{multirow,array}
\usepackage{xcolor}
\usepackage{algorithm}
\usepackage{algorithmic}
\usepackage{enumitem}
\usepackage{placeins}
\usepackage{flafter}
\usepackage{url}
\usepackage{microtype}
\usepackage[hidelinks]{hyperref}
\graphicspath{{figure/}}
\makeatletter
\renewcommand{\@notice}{}
\makeatother

\title{Diagnose Before Reporting: Anatomy-Guided Diagnostic Priors for 3D Chest CT Report Generation}

\author{
Jiawei Chen$^{1,5}$\quad
Yiming Shi$^{2}$ \quad
Pengcheng Shi$^{3}$ \quad
Yunhan Fang$^{4}$ \\
\bfseries
Jiaqi Liu$^{3}$ \quad
Xinglin Zhang$^{3}$ \quad
Yirong Chen$^{1}$ \quad
Minghui Zhang$^{1,4}$ \\[4pt]
  $^{1}$Shanghai AI Laboratory \quad
  $^{2}$Tsinghua University \\
  $^{3}$Medical Image Insights \quad
  $^{4}$Shanghai Jiao Tong University \quad
  $^{5}$Xi'an Jiao Tong University
}

\begin{document}
\maketitle
\begin{abstract}
Generated CT reports often omit clinically important findings or describe them vaguely. We address this problem with a diagnose-before-reporting pipeline that uses diagnostic priors to guide report generation. We first train an anatomy-aware 3D classifier on the CT-RATE training split, aligning anatomical regions of interest with target clinical findings to capture localized diagnostic context. The report generator is trained separately using CT volumes and reference reports. During SFT, reference diagnostic labels are converted into positive and negative diagnostic prompts, making the target clinical content explicit while the model learns to compose the report. This diagnostic-prior conditioning directs generation toward key clinical findings, with CT visual features supplying the imaging context for their description. At inference, the trained classifier predicts diagnostic categories directly from the CT volume; these predicted diagnostic priors replace the reference labels in the same prompt format and are combined with CT visual features to generate the report. For report generation on the public test set, our method achieves a Macro F1 of 0.5876, a CRG score of 0.5202, and a BLEU-Mean of 0.2791; for abnormality classification, it achieves Macro F1 scores of 0.6032 on the public test set. {\urlstyle{same}\textit{(Our method ranked first in the report-generation track and third in the classification track of the MICCAI 2025 Workshop VLM3D Challenge. Code and model weights are available at \url{https://github.com/yinghemedical/VLM3D-2025}.)}}
\end{abstract}

\section{Introduction}
\label{sec:introduction}

Radiology report generation translates medical images into descriptions of findings and diagnostic impressions that communicate imaging evidence to clinicians. Automating this process could reduce the effort required to draft reports while supporting radiologist review, motivating work on image-to-text models and clinical reporting assistants~\citep{chen2020r2gen,tanno2025collaboration}. For chest computed tomography (CT), the task requires integrating evidence across a three-dimensional volume and describing abnormalities distributed across multiple anatomical structures. Developments such as CT2Rep and CT-RATE have enabled systematic investigation of this volumetric reporting problem~\citep{hamamci2024ct2rep,hamamci2026generalist}.

A useful report must cover clinically relevant abnormalities and describe them clearly. Generated reports can omit important findings or produce vague statements that fail to communicate the underlying disease condition. Clinical evaluation studies show that linguistic similarity alone does not capture these errors~\citep{yu2023evaluating,bannur2024maira2}. Learning which abnormality-related content to include is challenging when report-generation objectives also reward frequently occurring normal statements~\citep{chen2025diallama}. We therefore use explicit diagnostic prompts to guide content selection and help the generator focus on the key clinical information in each CT examination.

We address content selection with a diagnose-before-reporting pipeline: an anatomy-guided classifier predicts diagnostic categories, and a report generator combines these predictions with CT visual features to describe the findings. Diagnostic prompting has been explored in PromptMRG, RaDialog, and Dia-LLaMA~\citep{jin2024promptmrg,pellegrini2026radialog,chen2025diallama}; our pipeline constructs these prompts through anatomy-guided classification for three-dimensional chest CT.

To obtain diagnostic prompts, we align anatomical regions of interest (ROIs) with the 18 target categories. Predicting all categories directly from a resized whole CT requires a single representation to distinguish abnormalities associated with different anatomical structures. Anatomical crops provide the corresponding regional context for these classification decisions~\citep{chen2025reg2rg}. A segmenter trained on regrouped TotalSegmentator labels~\citep{wasserthal2023totalsegmentator} defines six anatomical crops, while the full CT is retained for the medical-material category. A shared 3D encoder processes the crops and full CT separately, and category-specific masks associate each classification target with its assigned anatomical input. The resulting predictions provide the diagnostic priors for report generation.

The classifier and report generator are trained separately. The classifier learns abnormality recognition from training-set CT volumes and labels. Building on MedM-VL~\citep{shi2025medmvl}, the report model first undergoes image--report connector alignment. During supervised fine-tuning (SFT), it learns from CT visual features, reference reports, and positive and negative prompts constructed from ground-truth (GT) classification labels. These prompts guide report learning toward key abnormality categories, while the CT features provide visual context for their description. At inference, thresholded classifier predictions supply the prompts in the same format, and the generator combines them with CT visual features to produce the report.

We present an anatomy-guided diagnose-before-reporting pipeline that uses explicit diagnostic priors to guide report content. For report generation on the public test set, the pipeline achieves Macro F1 0.5876, CRG 0.5202, and BLEU-Mean 0.2791; for classification, it achieves Macro F1 scores of 0.6032 on the public test set and 0.6125 on the private test set.

\section{Related Work}
\label{sec:related-work}

\paragraph{From radiographs to volumetric report generation.}
Early image-to-report models introduced memory mechanisms to support report decoding and image--text alignment, as exemplified by R2Gen and cross-modal memory networks~\citep{chen2020r2gen,chen2021cmn}. Extending report generation to CT requires integrating visual information across a volume. CT-RATE provides paired CT volumes, reports, and abnormality annotations~\citep{hamamci2026generalist}; CT2Rep develops volumetric report generation~\citep{hamamci2024ct2rep}, while M3D supports reporting within a broader framework for 3D medical image understanding~\citep{bai2024m3d}. These developments establish the data and modeling foundations for CT report generation.

\paragraph{Anatomical guidance for report generation.}
Within image-to-report modeling, anatomical guidance makes regional visual information explicit. RGRG generates descriptions for selected anatomical regions in chest radiographs~\citep{tanida2023rgrg}, and MAIRA-2 links report findings to image locations~\citep{bannur2024maira2}. For CT, Reg2RG integrates local and global features with region--report alignment to support region-specific reporting~\citep{chen2025reg2rg}. These methods connect anatomical regions with report content, motivating the use of regional context when identifying abnormalities relevant to a report.

\paragraph{Diagnostic guidance for report generation.}
Complementing regional visual modeling, diagnostic prompts make the categories to describe explicit. PromptMRG uses diagnosis-aware prompts to condition report generation~\citep{jin2024promptmrg}, while RaDialog combines image representations with predicted structured findings~\citep{pellegrini2026radialog}. Dia-LLaMA introduces diagnostic prompts for CT reporting using disease-aware attention and a disease-prototype memory bank~\citep{chen2025diallama}. Our diagnose-before-reporting pipeline connects anatomical guidance with diagnostic prompting: a 3D classifier aligns anatomical ROIs with diagnostic categories, and its predictions provide diagnostic priors for report generation. The report generator learns from GT classification-label prompts during SFT and uses classifier-predicted prompts together with CT visual features at inference.

\section{Method}
\label{sec:method}

\begingroup
\setlength{\abovedisplayskip}{4pt}
\setlength{\belowdisplayskip}{4pt}
\setlength{\abovedisplayshortskip}{2pt}
\setlength{\belowdisplayshortskip}{2pt}

\subsection{Pipeline Overview}
\label{sec:method-overview}

We organize chest CT report generation into anatomy-guided abnormality classification followed by report composition. Figure~\ref{fig:track1-pipeline} presents the complete workflow. An anatomy-guided classifier first identifies abnormality categories from the CT volume. A vision--language model then combines these diagnostic results with CT visual features to generate the \emph{Findings} and \emph{Impressions}. This organization gives the report model explicit clinical content to focus on while retaining access to the image.

Let $I$ denote a CT volume, $y\in\{0,1\}^{18}$ its reference classification labels, and $R$ its reference report. The classifier $f_\phi$ and report generator $g_\theta$ are trained separately. Report SFT uses GT classification labels; at inference, the trained classifier supplies the diagnostic predictions. The following sections describe the classifier, the report model, and this training--inference procedure.

\begin{figure}[!htb]
  \centering
  \includegraphics[width=\linewidth]{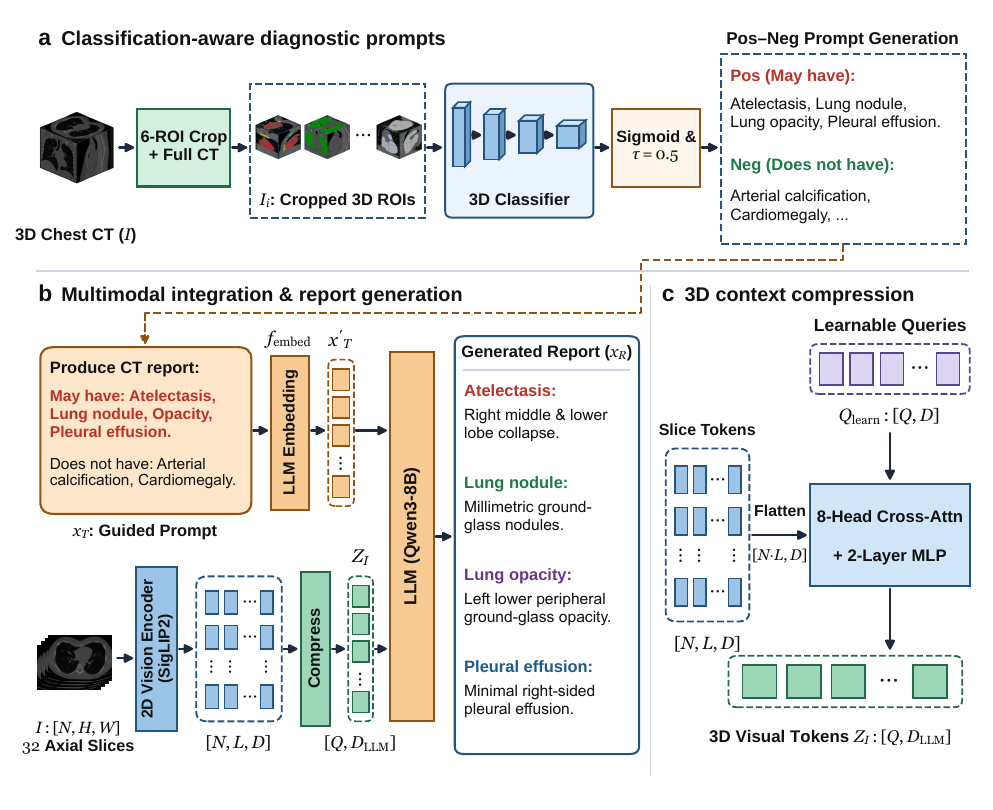}
  \caption{Overview of the diagnosis-guided 3D CT report generation framework. \textbf{a,} Upstream anatomical segmentation, anatomy-guided classification, and positive/negative diagnostic prompt generation. \textbf{b,} Multimodal integration combining text prompt embeddings ($x'_T$) with compressed 3D visual tokens ($Z_I$) inside an 8B language model to generate reports ($x_R$). \textbf{c,} Cross-attention 3D context compression condensing slice patch tokens into 729 queries.}
  \label{fig:track1-pipeline}
\end{figure}

\subsection{Anatomy-Guided Abnormality Classification}
\label{sec:method-track2}

\paragraph{Anatomical ROI groups.}
We organize the classification inputs into seven superclasses: arterial, heart, lung, trachea, hiatal, lymphadenopathy, and medical material. Figure~\ref{fig:roi-case} illustrates the six regional groups using a CT-RATE examination. The medical-material superclass uses the full CT volume.

\begin{figure}[!htb]
  \centering
  \includegraphics[width=\linewidth]{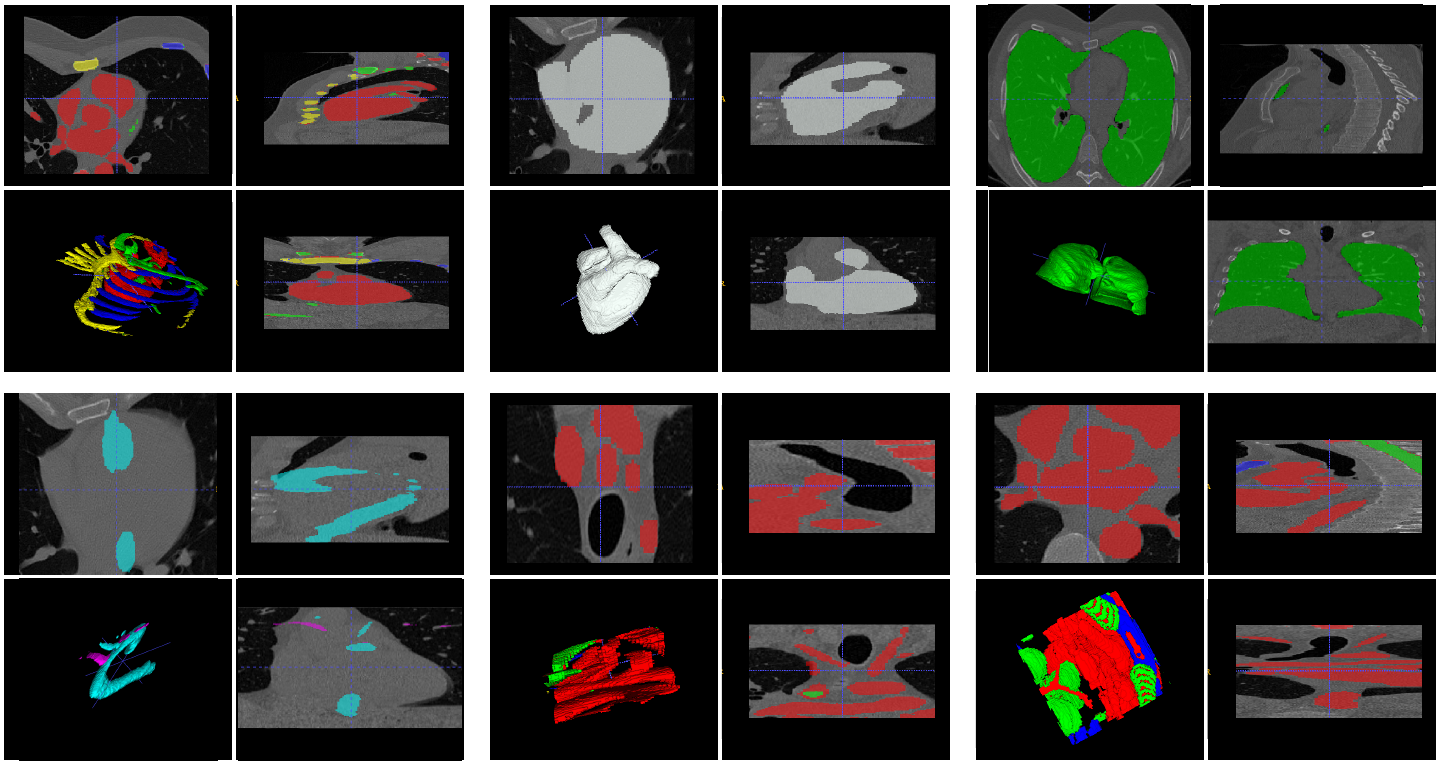}
  \caption{Anatomical ROI groups for anatomy-guided abnormality classification, illustrated using a CT-RATE examination. From left to right, the top row shows the arterial, heart, and lung superclasses; the bottom row shows the trachea, hiatal, and lymphadenopathy superclasses. Each group presents axial and sagittal views above a 3D rendering and a coronal view. Colored overlays show the anatomical segmentation used to guide ROI extraction. The medical-material superclass uses the full CT volume and is not shown.}
  \label{fig:roi-case}
\end{figure}

Table~\ref{tab:roi-mapping} maps the seven superclasses to the 18 CT-RATE classification targets. A binary assignment matrix $m_{r,c}$ selects the targets assigned to each input: $m_{r,c}=1$ when category $c$ belongs to superclass $r$. Each category belongs to one superclass, while the anatomical crops can overlap spatially.

\begin{table}[!htb]
  \centering
  \caption{Assignment of the 18 CT-RATE categories to seven superclasses. Each superclass uses an anatomical crop, except medical material, which uses the full CT.}
  \label{tab:roi-mapping}
  \small
  \setlength{\tabcolsep}{5pt}
  \renewcommand{\arraystretch}{1.05}
  \begin{tabular}{@{}>{\raggedright\arraybackslash}p{2.9cm}>{\raggedright\arraybackslash}p{\dimexpr\linewidth-3.85cm-4\tabcolsep\relax}>{\centering\arraybackslash}p{0.95cm}@{}}
    \toprule
    \textbf{Superclass} & \textbf{Target categories} & \textbf{Count} \\
    \midrule
    Arterial & \mbox{Arterial wall calcification} & 1 \\
    \addlinespace[2pt]
    Heart & \mbox{Cardiomegaly}; \mbox{Pericardial effusion}; \mbox{Coronary artery wall calcification} & 3 \\
    \addlinespace[2pt]
    Lung & \mbox{Emphysema}; \mbox{Atelectasis}; \mbox{Lung nodule}; \mbox{Lung opacity}; \mbox{Pulmonary fibrotic sequela}; \mbox{Pleural effusion}; \mbox{Mosaic attenuation pattern}; \mbox{Consolidation}; \mbox{Interlobular septal thickening} & 9 \\
    \addlinespace[2pt]
    Trachea & \mbox{Peribronchial thickening}; \mbox{Bronchiectasis} & 2 \\
    \addlinespace[2pt]
    Hiatal & \mbox{Hiatal hernia} & 1 \\
    \addlinespace[2pt]
    Lymphadenopathy & \mbox{Lymphadenopathy} & 1 \\
    \addlinespace[2pt]
    Medical material & \mbox{Medical material} & 1 \\
    \bottomrule
  \end{tabular}
\end{table}

\paragraph{Anatomical crop construction.}
We obtain anatomical masks using an nnU-Net segmentation model trained on regrouped TotalSegmentator labels~\citep{wasserthal2023totalsegmentator,isensee2021nnu,isensee2024nnunet}. For each regional input, the corresponding masks are combined and enclosed by an axis-aligned bounding box. We expand its side lengths by approximately 20\% to include surrounding context. For axis $u$, inclusive bounds $a_u,b_u$, and image size $n_u$, the expanded bounds are
\begin{equation}
  \begin{aligned}
  q_u&=\frac{a_u+b_u}{2},\qquad h_u=\frac{1.2(b_u-a_u+1)}{2},\\
  a'_u&=\max(0,\operatorname{int}(q_u-h_u)),\\
  b'_u&=\min(n_u-1,\operatorname{int}(q_u+h_u)),
  \end{aligned}
  \label{eq:roi-box}
\end{equation}
where $\operatorname{int}$ denotes integer truncation and both endpoints are included in the crop. The regional crops and full CT are resized to a common input size and normalized before classification.

\paragraph{Shared classifier and category-specific supervision.}
Figure~\ref{fig:track2-arch} presents the anatomy-guided abnormality classification architecture. A shared 3D ResEncUNet encoder processes the regional crops and full CT as separate batch elements. Global average pooling produces an embedding for a unified 18-class head, and the assignment matrix selects the classification targets associated with each input.

\begin{figure}[!htb]
  \centering
  \includegraphics[width=\linewidth]{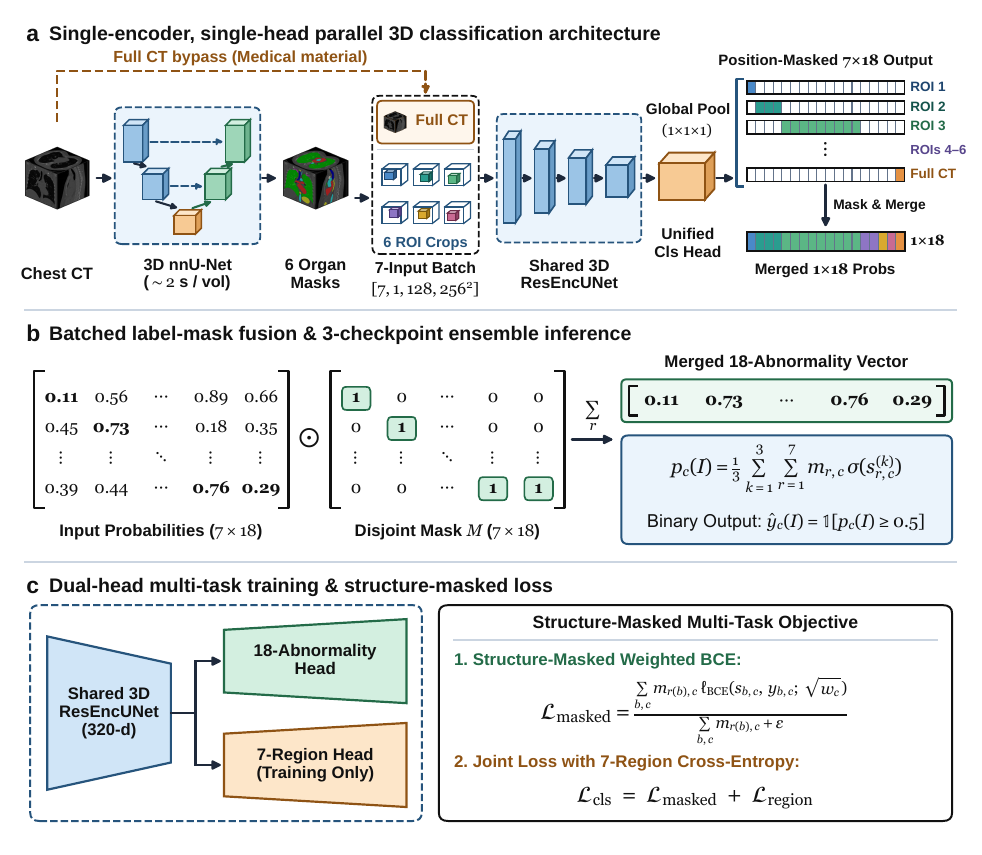}
  \caption{Anatomy-guided abnormality classification. \textbf{a,} Anatomical segmentation defines six regional crops, while the full CT is retained for the medical-material category. These inputs are processed by a shared 3D encoder and classification head. \textbf{b,} An ROI--category assignment mask selects each category's prediction from its corresponding anatomical input. Probabilities from three checkpoints are averaged and thresholded at 0.5 to obtain the abnormality labels used for report generation. \textbf{c,} Training combines category-masked, weighted binary cross-entropy with an auxiliary anatomical-group classification objective, linking abnormality recognition to anatomical context.}
  \label{fig:track2-arch}
\end{figure}

Given logit $s_{b,c}$, reference label $y_{b,c}$, and positive-class weight $w_c$, the classification loss is
\begin{equation}
  \mathcal{L}_{\mathrm{masked}}=
  \frac{\sum_{b,c}m_{r(b),c}\,\ell_{\mathrm{BCE}}(s_{b,c},y_{b,c};\sqrt{w_c})}
       {\sum_{b,c}m_{r(b),c}+\epsilon},
  \label{eq:masked-bce}
\end{equation}
where $r(b)$ identifies the anatomical input for batch element $b$. An auxiliary head predicts the anatomical group using label-smoothed cross-entropy. The combined objective is $\mathcal{L}_{\mathrm{cls}}=\mathcal{L}_{\mathrm{masked}}+\mathcal{L}_{\mathrm{region}}$, pairing abnormality classification with anatomical group recognition.

\paragraph{Abnormality prediction.}
At inference, the assignment matrix selects the probability for each category from its corresponding anatomical input. We average these probabilities across three classification checkpoints:
\begin{equation}
  p_c^{(k)}(I)=\sum_{r=1}^{7}m_{r,c}\,\sigma(s_{r,c}^{(k)}),\qquad
  p_c(I)=\frac{1}{3}\sum_{k=1}^{3}p_c^{(k)}(I),
  \label{eq:cls-ensemble}
\end{equation}
where $k$ indexes the checkpoints and $\sigma$ is the sigmoid function. This produces an 18-category probability vector $p=f_\phi(I)$, which supplies the abnormality predictions used by the report model.

\subsection{Diagnosis-Conditioned Report Generation}
\label{sec:method-track1}

\paragraph{Diagnostic prompt construction.}
We express a binary classification vector $v$ as positive and negative category lists:
\begin{equation}
  \mathcal{P}^{+}(v)=\{c\in\mathcal{C}:v_c=1\},\qquad
  \mathcal{P}^{-}(v)=\{c\in\mathcal{C}:v_c=0\},
  \label{eq:prompt-sets}
\end{equation}
where $\mathcal{C}$ is the CT-RATE category set. The text prompt $T(v)$ uses the following template:
\begin{quote}\small
\texttt{<image3d>}\\
Generate radiology report for the CT.\\
This patient may have the following diseases: $\mathcal{P}^{+}(v)$\\
This patient does not have the following diseases: $\mathcal{P}^{-}(v)$
\end{quote}
The positive list identifies clinical categories to describe, while the negative list supplies complementary diagnostic context (empty lists are denoted by \texttt{None}). Both lists are presented together with CT visual features to guide report composition.

\paragraph{CT visual representation.}
The report model builds on MedM-VL~\citep{shi2025medmvl}, using SigLIP2~\citep{tschannen2025siglip2} for visual encoding and Qwen3-8B~\citep{yang2025qwen3} for language generation. We encode 32 axial slices and concatenate their patch features into a volume-level sequence $Z$. This sequence retains visual context from across the examination for the report generator.

\paragraph{Visual compression and report decoding.}
As shown in Figure~\ref{fig:track1-pipeline}c, learned queries attend to the slice features, and an MLP projects the pooled representation into the language-model embedding space:
\begin{equation}
  \widetilde Z=\operatorname{MultiHeadAttn}(Q_{\mathrm{learn}},Z,Z),\qquad
  Z_I=W_2\,\operatorname{GELU}(W_1\widetilde Z+b_1)+b_2.
  \label{eq:attn-pooling}
\end{equation}
The connector compresses 23,328 slice patch tokens into 729 visual tokens. These tokens replace the \texttt{<image3d>} marker and enter the language model alongside the diagnostic text prompt (Figure~\ref{fig:track1-pipeline}b). The model generates the complete \emph{Findings} and \emph{Impressions} in one response.

\subsection{Training and Inference}
\label{sec:method-training}

\paragraph{Classifier training and visual--language alignment.}
We first train the anatomy-guided classifier on CT volumes and classification labels from the training split using the objective in Section~\ref{sec:method-track2}. The report model is optimized independently. Its first stage aligns the visual connector with the language model using image--report pairs: the vision encoder and language model are frozen, and only the connector is updated. The input at this stage is the image marker, and the target is the reference report.

\paragraph{Supervised fine-tuning with GT diagnostic prompts.}
The second stage jointly fine-tunes the report-model components on $(I,T(y),R)$ tuples. The prompt is constructed from GT classification labels, and the reference report provides the token-level supervision:
\begin{equation}
  \mathcal{L}_{\mathrm{report}}(\theta)
  =-\sum\nolimits_{(I,y,R)\in\mathcal{D}_{\mathrm{report}}}
       \sum\nolimits_{t=1}^{|R|}\log p_\theta(R_t\mid R_{<t},Z_I,T(y)).
  \label{eq:report-training}
\end{equation}
Conditioning on $T(y)$ makes the relevant abnormality categories explicit while the model learns to describe the CT. This stage updates the visual encoder, connector, and language model.

\paragraph{Inference with predicted diagnostic prompts.}
For a new examination, the trained classifier produces category probabilities, which are thresholded at 0.5 to construct $T(\hat y)$. The report is generated as
\begin{equation}
  \hat R=g_\theta\bigl(Z_I,T(\hat y)\bigr),\qquad
  \hat y_c=\mathbf{1}[f_\phi(I)_c\geq0.5].
  \label{eq:report-inference}
\end{equation}
Training and inference therefore use the same prompt format: GT classification labels supply the lists during SFT, and classifier predictions supply them during inference. The CT visual features accompany the diagnostic prompt in both stages.
\endgroup

\section{Experimental Setup}
\label{sec:experiments}

\paragraph{Data and evaluation settings.}
We use CT-RATE~\citep{hamamci2026generalist}, with 50,179 volume--report records used for report-model training and a fixed validation set of 3,039 volumes from 1,304 patients. The classifier is trained on the training split. The released report-model data builders combine training and validation records for both connector alignment and SFT; evaluation of the released checkpoint on the fixed validation set is therefore noted as in-sample. Report generation is evaluated on the fixed validation set and the challenge public test set (2,000 examinations and 36,000 category labels); abnormality classification is evaluated on the fixed validation set, the public test set, and the private test set. We report challenge ablations, validation evaluations, and test-set results separately.

\paragraph{Prompt conditions.}
We evaluate how diagnostic information affects report generation under the conditions in Table~\ref{tab:prompt-regimes}. The no-prompt baseline receives the CT image and reporting instruction. The label-assisted ablation uses GT classification labels with 10\% perturbation, termed ``90\% GT CLS Prompt'' in the challenge materials. The complete pipeline constructs its prompts from classifier predictions at threshold 0.5. Report SFT uses GT classification labels throughout.

\begin{table}[!htb]
  \centering
  \caption{Diagnostic prompt sources during report fine-tuning and evaluation.}
  \label{tab:prompt-regimes}
  \small
  \setlength{\tabcolsep}{6pt}
  \renewcommand{\arraystretch}{1.0}
  \hyphenpenalty=10000
  \begin{tabular}{@{}>{\raggedright\arraybackslash}p{3.4cm}>{\raggedright\arraybackslash}p{4.1cm}>{\raggedright\arraybackslash}p{\dimexpr\linewidth-7.5cm-4\tabcolsep\relax}@{}}
    \toprule
    \textbf{Setting} & \textbf{Source of label lists} & \textbf{Purpose} \\
    \midrule
    Report SFT & GT classification labels~$y$ & GT-conditioned report learning. \\
    \addlinespace[1pt]
    No-prompt baseline & No abnormality lists & CT and reporting instruction only. \\
    \addlinespace[1pt]
    Label-assisted ablation & GT labels with 10\% perturbation & Test diagnostic content guidance. \\
    \addlinespace[1pt]
    Pipeline inference & Classifier predictions $\hat y$ & Evaluate the complete pipeline. \\
    \bottomrule
  \end{tabular}
\end{table}

\paragraph{Implementation.}
For classification, the anatomical crops and full CT are resized to $128\times256\times256$ and Z-score normalized. The shared encoder has stage widths $[32,64,128,256,320,320]$ and a 320-dimensional pooled embedding. Training uses available anatomical masks; inference obtains them from the trained segmentation model, with empty regional masks represented by zero tensors. Segmentation preprocessing and crop extraction run on the GPU; the challenge materials report a reduction in preprocessing time from approximately 20 to 2 seconds per examination.

For report generation, intensities are clipped to $[-1000,1000]$ HU and resampled to $(1.5,0.75,0.75)$ mm spacing in depth--height--width order. Foreground cropping and volume resizing produce 32 axial slices of $384\times384$ pixels. SigLIP2 produces 729 patch features of dimension 1152 per slice. The connector uses 729 learned queries, eight attention heads, and a two-layer GELU MLP projecting to the 4096-dimensional language space.

\paragraph{Optimization.}
Report training uses bfloat16 precision and an effective batch size of 128. Connector alignment and SFT each run for one epoch, with learning rates of $10^{-3}$ and $2\times10^{-5}$, respectively. Both stages use cosine decay and 3\% warmup. The classifier uses SGD, cosine decay, and 3D spatial augmentation, with learning rates specified by each training configuration. Positive-class weights are square-root smoothed, with selected configurations assigning additional weight to rare categories. Final inference averages three classification checkpoints and uses one report checkpoint.

\paragraph{Evaluation metrics.}
Report quality is measured using BLEU-1--4, BLEU-Mean, ROUGE-L, METEOR, and CIDEr, together with clinical category agreement obtained through RadBERT-based label extraction~\citep{yan2022radbert}. Classification is evaluated using AUROC, F1, precision, recall, and accuracy over the 18 categories. We also report the challenge CRG score. These complementary measures assess report wording, diagnostic content, and upstream classification.

\section{Results}
\label{sec:results}

Our system ranked first in report generation and third in abnormality classification in the MICCAI 2025 Workshop VLM3D Challenge.\footnote{\footnotesize Official leaderboards: \href{https://research.forithmus.com/challenges/ct-report-generation}{Report Generation} and \href{https://research.forithmus.com/challenges/ct-abnormality-classification}{Multi-Abnormality Classification}.} We examine the effect of diagnostic prompts, evaluate report generation with classifier predictions, and analyze the anatomy-guided classifier.

\subsection{Effect of Diagnostic Guidance on Report Generation}
\label{sec:results-track1}

\begin{figure}[!htb]
  \centering
  \includegraphics[width=0.90\linewidth]{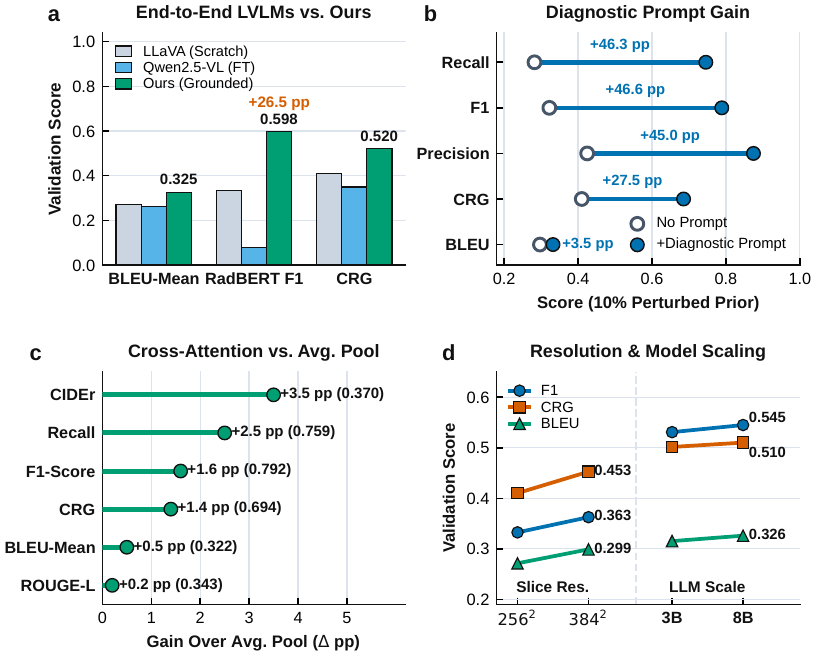}
  \caption{Report-generation comparisons across prompt, visual, and decoder configurations. \textbf{a,} Challenge validation comparison against end-to-end LVLMs (distinct from the public-test evaluation in Table~\ref{tab:t1-summary}). \textbf{b,} Effect of positive and negative category prompts constructed from GT labels with 10\% perturbation. \textbf{c,} Percentage-point improvement of learnable cross-attention over slice average pooling across six metrics. \textbf{d,} Comparisons of axial slice resolution ($256^2 \to 384^2$) and language-model configuration (Qwen2.5-3B $\to$ Qwen3-8B).}
  \label{fig:track1-ablations}
\end{figure}

\paragraph{Diagnostic prompts improve clinical category agreement.}
We first examine whether explicit abnormality categories help the generator select report content. In the challenge's SigLIP/Qwen2.5-7B ablation, adding prompts constructed from GT labels with 10\% perturbation increases F1 from 0.3226 to 0.7888, precision from 0.4248 to 0.8745, recall from 0.2824 to 0.7457, and CRG from 0.4102 to 0.6855. BLEU-Mean increases from 0.2972 to 0.3325 (Figure~\ref{fig:track1-ablations}b). This label-assisted comparison shows that explicit diagnostic categories provide useful guidance for report content.

\paragraph{Visual representation and language-model configuration.}
Under the same 90\% GT-label prompt condition, attention pooling improves F1 from 0.776 to 0.792 and CIDEr from 0.335 to 0.370 relative to average pooling (Figure~\ref{fig:track1-ablations}c). Without classification prompts, increasing slice resolution from $256^2$ to $384^2$ improves F1 from 0.3325 to 0.3626. With classifier-predicted prompts, replacing Qwen2.5-3B with Qwen3-8B improves F1 from 0.5309 to 0.5450 (Figure~\ref{fig:track1-ablations}d). Together, these comparisons motivate using diagnostic guidance alongside learned visual compression and the selected language model.

\subsection{Report Generation with Classifier Predictions}

\paragraph{Public test-set performance.}
The complete pipeline uses predicted abnormality categories to generate reports for 2,000 public-test examinations. It achieves Macro F1 0.5876, precision 0.5560, recall 0.6395, accuracy 0.8186, and CRG 0.5202. The corresponding lexical scores are BLEU-Mean 0.2791, ROUGE-L 0.2864, and METEOR 0.2335.

\paragraph{Baselines and validation evaluation.}
Table~\ref{tab:t1-summary} compares report generation across no-prompt baselines---including LLaVA~\citep{liu2023visual} and Qwen2.5-VL~\citep{bai2025qwen25vl}---and our anatomy-guided pipeline on the validation and public test sets. On the fixed validation set ($n=3{,}039$, in-sample for the released Qwen3-8B checkpoint conditioned on our anatomy-guided classifier predictions), the pipeline achieves Macro F1 0.5494, Micro F1 0.5963, BLEU-Mean 0.3000, ROUGE-L 0.3424, and CIDEr 0.1975.

\begin{table}[!htb]
  \centering
  \caption{Report-generation comparison across diagnostic prompt regimes. Validation baselines follow the challenge presentation's F1 definition; our validation and public-test rows report Macro F1.}
  \label{tab:t1-summary}
  \footnotesize
  \setlength{\tabcolsep}{4pt}
  \renewcommand{\arraystretch}{1.05}
  \begin{tabular}{@{}lclrrr@{}}
    \toprule
    \textbf{Method} & \textbf{CT input} & \textbf{Diagnostic prompt} & \textbf{BLEU-Mean} & \textbf{Report F1} & \textbf{CRG} \\
    \midrule
    Baseline (LLaVA, val.) & \checkmark & None & 0.2713 & 0.3325 & 0.4102 \\
    Baseline (Qwen2.5-VL, E2E, val.) & \checkmark & None & 0.2615 & 0.0789 & 0.3496 \\
    Baseline (SigLIP+Qwen2.5-7B, val.) & \checkmark & None & 0.2972 & 0.3226 & 0.4102 \\
    \midrule
    Anatomy-guided (Ours, validation set) & \checkmark & Multiple ROI classifier & 0.3000 & 0.5494 & 0.5431 \\
    Anatomy-guided (Ours, public test) & \checkmark & Multiple ROI classifier & 0.2791 & \textbf{0.5876} & 0.5202 \\
    \bottomrule
  \end{tabular}\\[3pt]
  \begin{minipage}{\linewidth}
    \footnotesize
    E2E denotes end-to-end fine-tuning directly from CT images without diagnostic prompts.
    $^{*}$Evaluated on the fixed validation set ($n=3{,}039$) using the released 8B report model (in-sample).
  \end{minipage}
\end{table}

\begin{figure}[!htb]
  \centering
  \includegraphics[width=0.80\linewidth]{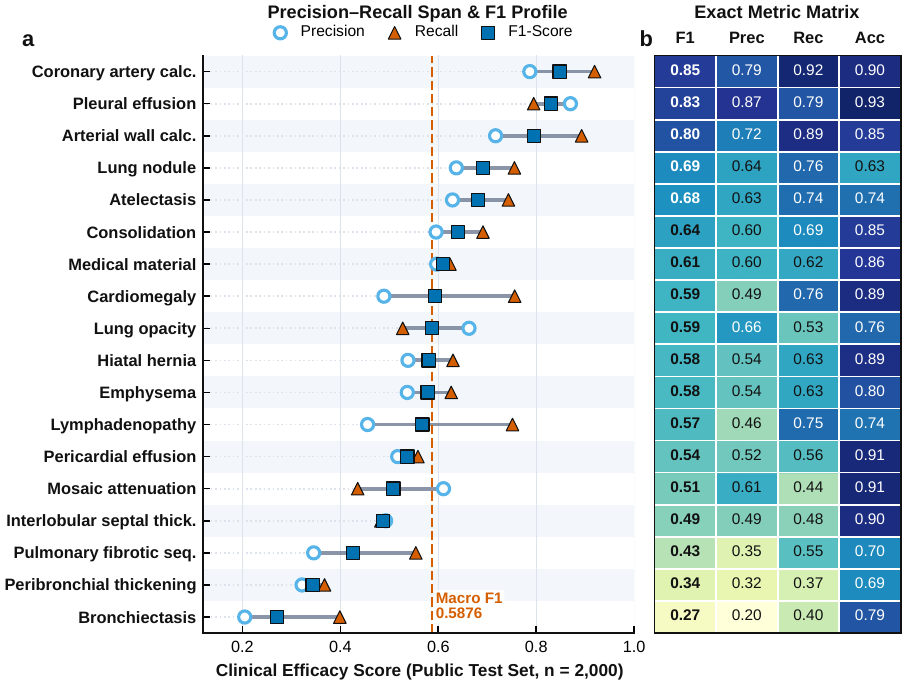}
  \caption{Reported per-category agreement of generated reports on the public test set ($n=2{,}000$). \textbf{a,} Precision, recall, and F1 by category, relative to Macro F1 (0.5876). \textbf{b,} Four-metric summary. Metrics are computed from abnormality labels extracted from the generated reports.}
  \label{fig:track1-per-pathology}
\end{figure}

\paragraph{Per-category report performance.}
Figure~\ref{fig:track1-per-pathology} shows the report-generation results by category. F1 reaches 0.8480 for coronary artery wall calcification, 0.8307 for pleural effusion, and 0.7954 for arterial wall calcification. Peribronchial thickening and bronchiectasis yield lower F1 scores of 0.3433 and 0.2707. The variation across categories motivates examining the diagnostic predictions supplied by the classifier.

\FloatBarrier

\subsection{Anatomy-Guided Abnormality Classification}
\label{sec:results-track2}

\paragraph{Anatomical context improves classification.}
Table~\ref{tab:t2-summary} compares anatomical inputs with direct classification from the full CT. At an input size of $128\times256\times256$, anatomy-guided classification improves validation Macro F1 from 0.5526 to 0.6129 and AUROC from 0.8330 to 0.8700. Increasing the full-CT resolution to $160\times320\times320$ yields F1 0.5268. These results support associating abnormality categories with their relevant anatomical context.

\begin{figure}[!htb]
  \centering
  \includegraphics[width=0.85\linewidth]{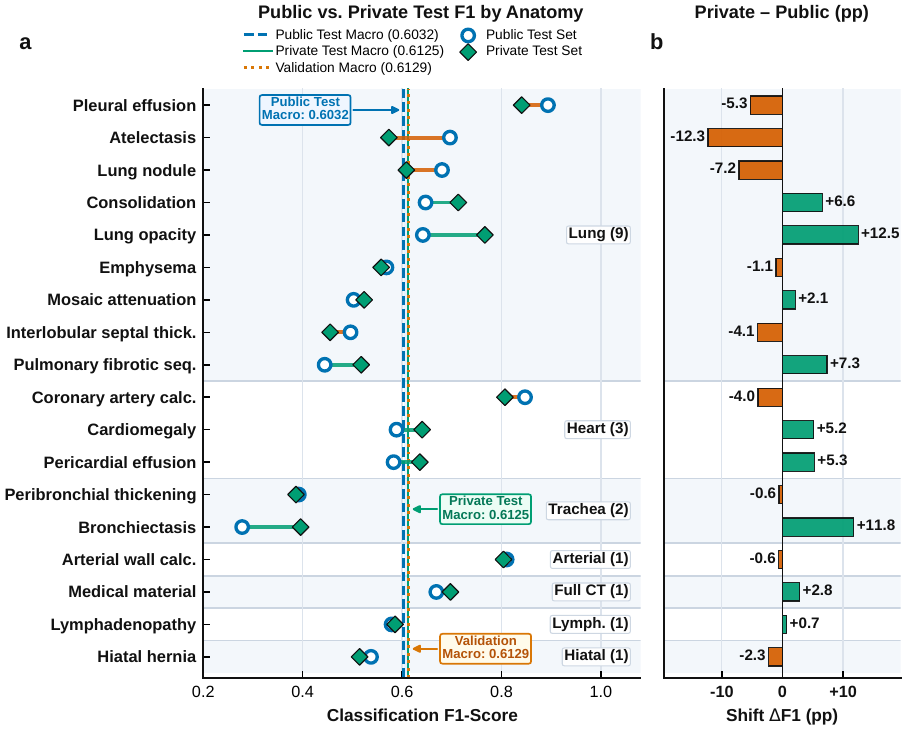}
  \caption{Per-category classification F1 across the public test set (Macro F1 0.6032) and private test set (Macro F1 0.6125) alongside the overall validation Macro F1 reference (0.6129), grouped by anatomical input. \textbf{a,} Paired public and private test-set F1 scores with cohort Macro F1 reference lines. \textbf{b,} Signed shift (private minus public, in percentage points; mean $+0.93$~pp).}
  \label{fig:track2-per-class}
\end{figure}

\paragraph{Test-set and per-category results.}
Across the validation, public test, and private test sets, the three-checkpoint ensemble achieves Macro F1 scores of 0.6129 on validation, 0.6032 (AUROC 0.8465, accuracy 0.8209, precision 0.5499, recall 0.6807, CRG 0.5351) on the public test set, and 0.6125 on the private test set (Table~\ref{tab:t2-summary}). Figure~\ref{fig:track2-per-class} compares per-category F1 between the public and private test sets alongside the overall validation Macro F1 reference (0.6129). Public and private test-set F1 scores are, respectively, 0.6419 and 0.7666 for lung opacity, 0.2784 and 0.3960 for bronchiectasis, 0.6964 and 0.5735 for atelectasis, and 0.6804 and 0.6087 for lung nodule. These profiles characterize the diagnostic predictions used to condition report generation.

\begin{table}[!htb]
  \centering
  \caption{Classification results across the validation, public test, and private test sets. Dimensions denote the size of each input. The ROI classifier also uses the full CT for medical material. Validation precision and recall follow the repository evaluation record.}
  \label{tab:t2-summary}
  \footnotesize
  \setlength{\tabcolsep}{3pt}
  \begin{tabular}{llrrrrrr}
    \toprule
    Cohort & CT input & CRG & AUROC & Macro F1 & Acc. & Prec. & Recall \\
    \midrule
    Validation & Whole CT $[160,320,320]$ & -- & -- & 0.5268 & 0.8237 & 0.5182 & 0.5585 \\
    Validation & Whole CT $[128,256,256]$ & 0.5142 & 0.8330 & 0.5526 & 0.8050 & 0.4762 & 0.6850 \\
    Validation & ROI crops $[128,256,256]$ & 0.5368 & 0.8700 & 0.6129 & 0.8514 & 0.5774 & 0.6578 \\
    \midrule
    Public test & ROI crops $[128,256,256]$ & 0.5351 & 0.8465 & 0.6032 & 0.8209 & 0.5499 & 0.6807 \\
    Private test & ROI crops $[128,256,256]$ & -- & -- & \textbf{0.6125} & -- & -- & -- \\
    \bottomrule
  \end{tabular}
\end{table}

\FloatBarrier
\FloatBarrier
\section{Discussion and Limitations}
\label{sec:limitations}

The central finding is that abnormality categories can serve as useful content cues for CT report generation. The label-assisted experiment shows that an informative prompt substantially changes clinical label agreement, while the classifier-prompted evaluations test the practical pipeline with imperfect labels. The ROI classifier and visual connector support this interface: one provides category predictions from regional image evidence, and the other supplies visual context to the generator.

\paragraph{GT-to-prediction mismatch.}
The report model is fine-tuned with GT classification prompts but deployed with predicted prompts. A false positive can encourage an unsupported statement, and a false negative can put a real finding in the negative list. The generator has image access, but the available experiments do not quantify how often it corrects a mistaken prompt. The 10\% GT perturbation experiment is useful for studying label assistance; random label corruption is not equivalent to classifier errors. The fixed 0.5 threshold also discards uncertainty, and classification probabilities have not been demonstrated to be calibrated.

\paragraph{Scope of anatomical and label coverage.}
The prompt vocabulary covers 18 CT-RATE abnormalities. Findings outside that vocabulary receive no explicit category cue. The six local crops depend on segmentation quality and bounding-box coverage, and the expanded crops include surrounding tissue. The hiatal and lymphadenopathy groups are context regions, not lesion segmentations. Whole-volume resizing and 32-slice report encoding can still lose subtle spatial detail. Region-masked classification supervision does not provide voxel-level localization supervision to the report model.

\paragraph{Limits of the experimental evidence.}
The final released report checkpoint includes validation records in its training data, so its validation results on the fixed split reflect in-sample evaluation. The presentation ablations do not include all per-run manifests or uncertainty estimates. Comparisons that change both decoder family and parameter count cannot isolate a pure scaling effect, and comparisons of six regional crops plus the full CT against a single full-CT input do not match total voxel-processing cost. Finally, RadBERT-derived label agreement is not a substitute for expert assessment of report completeness and factual accuracy.

Future evaluation should match training and test prompt conditions more closely, test recovery from specific classifier errors, and compare uncertainty-aware prompts with binary lists. Evaluation on external cohorts and blinded radiologist review would assess generalization beyond the challenge data and the completeness and factual accuracy of generated reports.

\section{Conclusion}
\label{sec:conclusion}

We presented a diagnose-before-reporting pipeline that uses anatomy-guided diagnostic priors for 3D chest CT report generation. An anatomy-guided classifier is trained on the training split, and a separate report model is fine-tuned with GT diagnostic labels expressed as positive and negative text prompts. At inference, classifier predictions supply those diagnostic prompts, helping the generator focus on relevant clinical findings while also reading CT visual features. For report generation on the public test set, the pipeline achieves Macro F1 0.5876, CRG 0.5202, and BLEU-Mean 0.2791; for classification, it achieves Macro F1 scores of 0.6032 on the public test set and 0.6125 on the private test set. It ranked first in the report-generation track and third in the classification track of the MICCAI 2025 Workshop VLM3D Challenge.

\bibliographystyle{plainnat}
\bibliography{bib/references}
\end{document}